\documentclass[10pt,twocolumn,letterpaper]{article}
\usepackage[pagenumbers]{cvpr}
\usepackage[T1]{fontenc}
\usepackage{amsfonts}
\usepackage{graphicx}
\graphicspath{{figs/}}
\usepackage{multirow,array,colortbl}
\usepackage{microtype}
\usepackage{hyperref}
\hypersetup{
  hidelinks,
  pdftitle={CoverSVR: Coverage-Aware Slice-to-Volume Reconstruction for Adaptive Fetal MRI Acquisition},
  pdfauthor={Aaron Olender, Dafna Ben Bashat, and Leo Joskowicz}
}
\makeatletter
\def\bstctlcite#1{\@bsphack\@for\@citeb:=#1\do{\immediate\write\@auxout{\string\citation{\@citeb}}}\@esphack}
\makeatother
\newcommand{\preprintteaser}{\begingroup\centering
    \centering
    \captionsetup{hypcap=false,skip=3pt}
    \includegraphics[width=0.84\textwidth,alt={CoverSVR estimates slice motion, splats acquired slices, inpaints the brain, identifies coverage gaps, and prescribes follow-up slices.}]{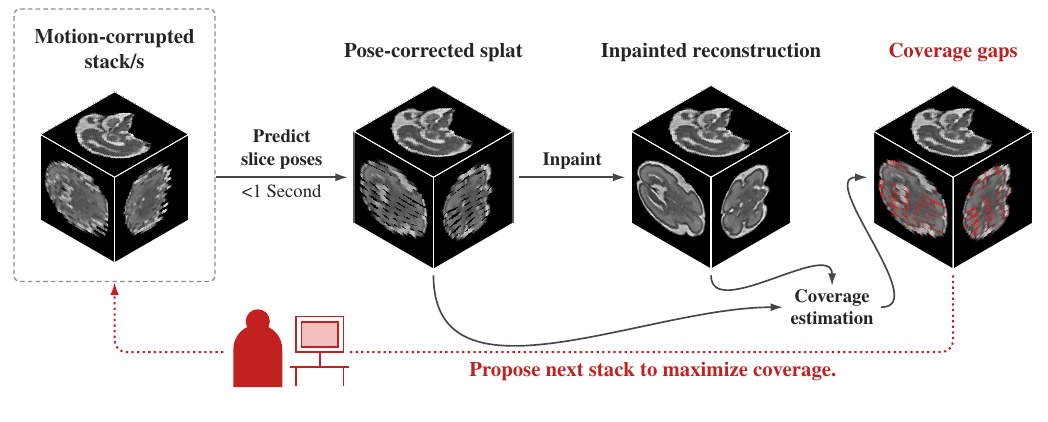}\par
    \captionof{figure}{CoverSVR uses reconstructed anatomy and coverage gaps to guide follow-up acquisition.}
    \label{fig:teaser}
  \par
  \endgroup
  \vspace{0.5em}
}
\makeatletter
\patchcmd{\@maketitle}{\vskip .375in}{\vspace*{-0.15in}}{}{\PackageError{CoverSVR}{Title top spacing patch failed}{}}
\patchcmd{\@maketitle}{\Large \bf \@title}{\fontsize{17}{19}\selectfont\bfseries \@title}{}{\PackageError{CoverSVR}{Title font patch failed}{}}
\patchcmd{\@maketitle}{\vspace*{24pt}}{\vspace*{18pt}}{}{\PackageError{CoverSVR}{Title author spacing patch failed}{}}
\patchcmd{\@maketitle}{\vskip .5em}{\vskip 0pt}{}{\PackageError{CoverSVR}{Author spacing patch failed}{}}
\patchcmd{\@maketitle}{\vspace*{12pt}}{\vspace*{0pt}}{}{\PackageError{CoverSVR}{Title spacing patch failed}{}}
\g@addto@macro\@maketitle{\preprintteaser}
\makeatother
\begin{document}
\raggedbottom
\bstctlcite{ReferenceFormatControl}

\title{CoverSVR: Coverage-Aware Slice-to-Volume Reconstruction\\
for Adaptive Fetal MRI Acquisition}

\author{Aaron Olender$^{1}$ \qquad Dafna {Ben~Bashat}$^{2,3}$ \qquad Leo Joskowicz$^{1}$\\
{\normalsize $^{1}$School of Computer Science \& Engineering, Hebrew University of Jerusalem}\\
{\normalsize $^{2}$Gray Faculty of Medical \& Health Sciences, Tel Aviv University}\\
{\normalsize $^{3}$Sagol Brain Institute, Tel Aviv Sourasky Medical Center}\\
{\normalsize\texttt{aaron.olender@mail.huji.ac.il}}
}
\date{}
\maketitle

\begin{abstract}
Fetal brain magnetic resonance imaging is used to evaluate suspected central nervous system abnormalities when
prenatal ultrasound is inconclusive. Clinical protocols acquire rapid two-dimensional slices with high in-plane resolution
and greater slice thickness to limit motion artifacts. Slice-to-volume reconstruction
(SVR) combines motion-corrected slices into a high-resolution isotropic volume, but
unobserved anatomy may require additional acquisition. Existing methods typically run
after scanning and do not estimate coverage to guide follow-up acquisition. We
present CoverSVR, a feed-forward multi-stack SVR framework for coverage-guided acquisition.
CoverSVR estimates motion from partial or complete stacks, splats the acquired slices into
a shared three-dimensional reference frame, and estimates the brain extent. Comparing the splatted slices with the
estimated brain extent identifies uncovered regions and guides follow-up slice placement.
In simulation, calibrated coverage estimates tracked ground truth with a correlation of 0.97.
By targeting the predicted gaps, follow-up acquisition exceeded the coverage of a
complete 64-slice orthogonal stack using 25\% fewer follow-up slices. After a simulated interruption, CoverSVR achieved
coverage similar to that of an uninterrupted stack, using 42\% fewer additional slices
than a full repeat. Compared with the strongest baseline in each setting, it reduced
three-stack endpoint error from 3.66 to 2.77\,mm and more than halved the error for partial
acquisitions containing only 20\% of a stack's foreground slices.
With optimized motion inference taking 48\,ms on a single H100 graphics processing unit, CoverSVR
offers a path from fixed acquisition protocols toward coverage-guided slice prescription
during scanning.
\end{abstract}

\section{Introduction}
\label{sec:intro}
Fetal brain MRI is used when prenatal ultrasound raises concern about a central
nervous system abnormality or cannot fully characterize the fetal
brain~\cite{prayer2023isuog,luis2026translation}. While ultrasound remains the first-line screening tool, MRI
offers higher soft-tissue contrast, a larger field of view, and multi-planar views of the
developing brain. These advantages matter clinically: when ultrasound findings are
uncertain or incomplete, in-utero MRI raises diagnostic accuracy from 68\% to
93\%~\cite{griffiths2017meridian}, and an accurate diagnosis informs prognosis, parental
counseling, delivery planning, and neonatal care~\cite{glenn2010fetal}.

Rapid, unpredictable fetal motion or involuntary maternal motion can occur during fetal
brain MRI. Clinical protocols therefore use fast 2D scan sequences, such as single-shot
fast spin echo (SSFSE), instead of direct 3D acquisition~\cite{aertsen2020fetal,
glenn2010fetal}. Although each slice is acquired quickly enough to limit within-slice
motion, the fetus may move between slice acquisitions, so neighboring slices no longer share a
common reference frame. Slice-to-volume reconstruction (SVR) addresses this misalignment by
estimating slice poses and combining the aligned slices into a high-resolution isotropic
3D volume that can be reformatted into standard anatomical planes.

Fetal brain MRI protocols acquire stacks in multiple orientations to obtain
diagnostically adequate views and sufficient brain coverage for reconstruction despite
fetal motion~\cite{aertsen2020fetal,malamateniou2013motion}.
This redundant acquisition increases scan time, maternal discomfort, and scanner
occupancy, yet does not ensure full brain coverage. Fetal and maternal motion can shift the brain relative to
the prescribed slice locations, leaving some brain regions sparsely sampled or unobserved
despite multiple scans. These coverage gaps may remain undetected until offline
reconstruction and can degrade reconstruction quality. When quality or coverage is
insufficient, additional imaging or patient recall may be
needed~\cite{gyftopoulos2016patient,jang2023clinical,malamateniou2013motion}. The
limitation is that acquisition remains open-loop: operators
have no quantitative estimate of which anatomy has been directly observed or which
additional slices would most effectively close the remaining gaps.

Classical SVR methods could in principle provide the geometric information needed to
estimate coverage and guide the acquisition of the missing slices. However, they rely on iterative
slice-to-volume registration and reconstruction, which typically require minutes to
hours~\cite{ebner2020automated,kuklisova2012reconstruction}, limiting rapid feedback
during acquisition. Learning-based methods accelerate parts of this
pipeline but introduce other trade-offs. Among these, FC-SVR~\cite{fcsvr2024} enables
efficient feed-forward inference but is limited to a single stack, whereas
SVoRT~\cite{svort2022} supports multiple stacks but remains iterative. Moreover,
existing methods do not explicitly estimate the remaining coverage gaps or use them to
recommend which spatial regions should be acquired next. No existing method combines
feed-forward inference, multi-stack input, and interpretable coverage information for a
closed-loop acquisition workflow.

To close this loop, a method must process incomplete inputs, identify the anatomy of
interest, and update the reconstruction and coverage estimate as slices are acquired,
allowing the operator to assess whether targeted follow-up is needed. We therefore treat
reconstruction and acquisition as a coupled process: each reconstruction identifies the
remaining coverage gaps, which then direct the next acquisition.

We introduce CoverSVR, an online, feed-forward, multi-stack SVR framework. Inspired by
feed-forward multi-view reconstruction methods that jointly estimate view poses and 3D
structure~\cite{wang2025vggt}, we treat the acquired slices as unposed 2D views of a 3D
anatomy. CoverSVR encodes each slice independently and aggregates information
across slices using attention to predict dense displacement fields in a single pass,
without test-time optimization. It then splats the motion-corrected slices into a common
volume, revealing which anatomy is covered by the acquired data. By comparing
direct slice support with the estimated brain extent, it identifies unobserved anatomy
and recommends targeted follow-up slices.
Because this coverage estimate is available during the scan, each follow-up acquisition
can target the anatomy not yet observed. CoverSVR is the first fetal SVR framework in
which reconstruction-derived coverage guides the choice of the next slices to acquire. 
The main contributions are:
\begin{enumerate}[leftmargin=*]
\item \textbf{Anatomical coverage estimation.}
A method to compute a voxel-wise coverage map directly from the splatting weights and
estimate the full brain extent from the inpainted reconstruction, revealing brain regions
without direct support from acquired slices.

\item \textbf{Coverage-guided acquisition recommendation.}
A method that uses the estimated coverage gaps to recommend where additional slices should
be acquired, targeting regions that remain insufficiently covered.

\item \textbf{Feed-forward SVR for evolving acquisitions.}
A feed-forward model that updates reconstruction from one or more complete or partial
stacks, with optimized three-stack motion inference taking 48\,ms.
\end{enumerate}
\section{Related Work}
\label{sec:related}
\paragraph{\normalsize{Slice-to-volume reconstruction}}
Classical SVR methods alternate between registering motion-corrupted 2D slices to an
estimated 3D volume and updating it through super-resolution
reconstruction~\cite{ebner2020automated,gholipour2010robust,kuklisova2012reconstruction,tourbier2015efficient}.
This iterative optimization is computationally expensive and is applied offline, after scanning.

Learning-based methods seek to accelerate this process by focusing on slice-pose
estimation~\cite{svrnet,planeinvol}. SVoRT~\cite{svort2022} iteratively refines
transformer-predicted slice poses alongside volume reconstruction across multiple stacks.
AFFIRM~\cite{affirm2023} incorporates features from the reconstructed volume into
iterative motion estimation. FC-SVR~\cite{fcsvr2024} performs feed-forward motion
estimation and splatting-based reconstruction for a single stack. cSVR~\cite{firenze2026}
estimates slice motion in a single feed-forward pass, followed by model-based
reconstruction and optional iterative pose refinement. Its current implementation and
evaluation are limited to three orthogonal stacks.

\paragraph{\normalsize{Per-subject volume representations}}
NeSVoR~\cite{nesvor2023} represents the reconstructed volume as an implicit neural
function mapping spatial coordinates to image intensities. Meta-learning is used to
accelerate per-subject optimization~\cite{dannecker2025meta}. Other approaches reconstruct
volumes using explicit 3D Gaussian primitives, optimizing their positions, shapes, and
intensities to explain the acquired slices~\cite{dannecker2026gaussians,wang2026selfsup}.
Although these approaches achieve high reconstruction quality, they still require
per-subject optimization, taking tens to hundreds of seconds.

\paragraph{\normalsize{Feed-forward multi-view 3D reconstruction}}
Recent multi-view methods infer 3D geometry from images from unknown poses.
DUSt3R~\cite{dust3r2024} and MASt3R~\cite{mast3r2024} perform regression over dense point
maps. PF-LRM~\cite{pflrm2024} uses cross-image attention to jointly predict the camera
poses and a 3D reconstruction of the imaged object. VGGT~\cite{wang2025vggt} alternates
frame-wise
attention for each image and global attention across all images to jointly predict camera
poses, depth maps, and point maps from a variable number of input images. Since MRI slices
are akin to unposed images, CoverSVR adapts this architecture to estimate motion from a
variable number of slices and stacks.

\paragraph{\normalsize{Next-best-view and coverage planning}}
Next-best-view methods select new observations from partial scene representations using
information gain, visibility of unobserved regions, or expected coverage
improvement~\cite{connolly1985nbv,isler2016informationgain,scott2003viewplanning}.
CoverSVR addresses a related problem in fetal brain MRI: it estimates which anatomical
regions have been observed and which remain uncovered. We then use a deterministic greedy
procedure to select additional acquisitions, focusing on the coverage information rather
than on designing a new planning algorithm.

\paragraph{\normalsize{Automated fetal MRI acquisition planning}}
Conventional fetal MRI relies on localizer scans from which operators manually identify
fetal anatomy and prescribe subsequent acquisition planes. Research systems automate this
process by detecting fetal anatomical landmarks and prescribing standard brain
planes~\cite{hoffmann2021headpose,nevessilva2024planning} or phase-contrast flow
planes~\cite{nevessilva2025flow}. Other approaches address fetal motion during scanning.
Deep predictive motion tracking~\cite{singh2020dpmt} estimates and predicts head motion
from sequences of diagnostic slices, whereas E(3)-Pose~\cite{mut2025e3pose} estimates head
pose from additional low-resolution 3D navigators acquired before each slice. These
methods focus on plane prescription or motion tracking rather than on identifying missing
anatomical coverage.

\paragraph{\normalsize{Adaptive acquisition and scan-time reconstruction}}
Methods for adaptive MRI acquisition in k-space propose active policies to select
subsequent measurements based on previously acquired
data~\cite{bakker2020experimental,pineda2020active}. FetMRQC~\cite{sanchez2023fetmrqc} and
deep-learning quality assessment~\cite{largent2021iqa} evaluate acquired fetal MRI stacks
but do not guide acquisition. Gagoski et al.~\cite{gagoski2022reacq} developed a
closed-loop acquisition method that detects motion-degraded slices and automatically
reacquires them after each stack; it targets image quality rather than anatomical
coverage. A scanner-integrated SVR workflow~\cite{uus2025scannerbased} provides
reconstructed volumes minutes after the final stack is acquired but does not identify
missing anatomical coverage or recommend additional acquisitions. CoverSVR instead
estimates voxel-wise coverage to guide targeted follow-up imaging.

\section{Method}
\label{sec:method}

\begin{figure*}[tbp]
\centering
\includegraphics[width=0.88\linewidth,alt={Four-step CoverSVR pipeline with feedback from coverage-guided acquisition to acquired stacks.}]{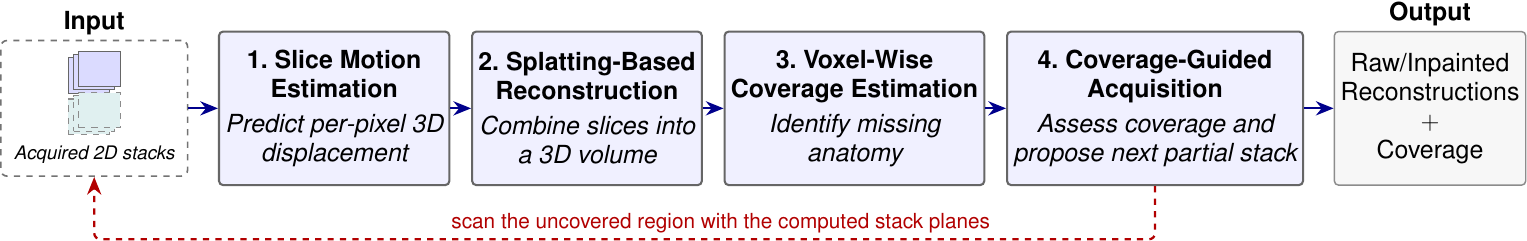}
\caption{\textbf{CoverSVR coverage-guided acquisition pipeline.}
The input is a variable number of partially and fully acquired 2D fetal brain MRI stacks;
the outputs are the raw splat, inpainted reconstruction, coverage map, and coverage fraction.
\textbf{1)}~A per-pixel 3D displacement field is computed for every slice in a single
feed-forward pass.
\textbf{2)}~The motion-corrected slices are splatted into a common 3D grid
(\emph{observed region}) and completed by a frozen FC-SVR inpainter, which estimates the
extent of the fetal brain.
\textbf{3)}~Each brain voxel is marked as covered or missing according to whether
splatting supplied it with slice data.
\textbf{4)}~The coverage-gap map is used to propose planes for a targeted follow-up partial
stack. After each additional stack, the loop repeats with the initial brain extent held
fixed (dashed line).
}
\label{fig:coversvr_pipeline}
\end{figure*}

Given slices from complete or partial stacks, CoverSVR proceeds in four steps
(Fig.~\ref{fig:coversvr_pipeline}): slice motion estimation (Section~\ref{sec:motion}),
splatting-based reconstruction (Section~\ref{sec:splatting}), voxel-wise coverage
estimation (Section~\ref{sec:coverage}), and coverage-guided acquisition
(Section~\ref{sec:policy}). We describe them next.

\subsection{Problem Setup}
\label{sec:acquisition}

Let $v : \mathbb{R}^3 \to \mathbb{R}$ be the continuous image intensity field of the fetal
brain. A single acquisition session produces $S$ slice stacks, where stack $j$ contains
$n_j$ acquired slices. The total number of slices is $n = \sum_{j=1}^{S} n_j$, indexed
across all stacks as $i = 1,\dots,n$. For each slice $i$, $j(i) \in \{1,\dots,S\}$
identifies its stack and $k(i)$ its original position within that stack. Partial stacks
retain these original positions.

Each slice $\mathbf{s}_i \in \mathbb{R}^{H \times W}$ is acquired on a 2D plane using
a fast sequence, e.g., SSFSE. We assume negligible motion during each slice acquisition.
The pose of slice $\mathbf{s}_i$ in scanner coordinates is given by a rigid transformation
$T_i = (R_i, \mathbf{t}_i) \in \mathrm{SE}(3)$. Here, $R_i \in \mathrm{SO}(3)$ is a
rotation and $\mathbf{t}_i \in \mathbb{R}^3$ is a translation vector.
Slice acquisition follows the forward model~\cite{kuklisova2012reconstruction, fcsvr2024}:
\begin{equation*}
s_i(x, y) = \int_{-\infty}^{\infty} \bigl(v \circ T_i\bigr)(x, y, z)\; h(z)\; \mathrm{d}z
+ \varepsilon_i(x, y)
\end{equation*}
where $(x, y)$ are in-plane coordinates, $h(\cdot)$ is the through-plane point spread
function (PSF) that weights the contribution of tissue at different depths within the
acquired slice, and $\varepsilon_i(x, y)$ represents acquisition noise and other
MR-induced errors.

Without fetal motion, all slices within a stack share a common orientation and
are separated by a known slice spacing $\Delta z$. Fetal motion between slice acquisitions
perturbs each slice's pose, making the stack geometrically inconsistent.
We model each slice's perturbation with a separate rigid transformation. We
decompose each transformation as $T_i = T_i^{\mathrm{nom}} \circ \delta T_i$, where
$T_i^{\mathrm{nom}}$ is the nominal (prescribed) slice pose and $\delta T_i \in
\mathrm{SE}(3)$ is the unknown motion-induced perturbation. Let
$\mathbf{q}_i(x,y)=[x,y,0]^\top$ denote a pixel in physical slice coordinates.
Its nominal 3D location is
$\mathbf{p}_i^{\mathrm{nom}}(x,y)=T_i^{\mathrm{nom}}\mathbf{q}_i(x,y)$, and its
motion-perturbed location is
$\mathbf{p}_i^{\mathrm{gt}}(x,y)=T_i\mathbf{q}_i(x,y)$.
Following FC-SVR~\cite{fcsvr2024}, we represent rigid slice motion by its induced
per-pixel displacement field:
\begin{equation*}
\mathbf{d}_i^*(x,y)
=
\mathbf{p}_i^{\mathrm{gt}}(x,y)
-
\mathbf{p}_i^{\mathrm{nom}}(x,y),
\qquad
\mathbf{d}_i^* \in \mathbb{R}^{H \times W \times 3}.
\end{equation*}
CoverSVR directly predicts a displacement field $\hat{\mathbf{d}}_i$, yielding the
dense endpoint estimate $\tilde{\mathbf{p}}_i(x,y)=\mathbf{p}_i^{\mathrm{nom}}(x,y)
+\hat{\mathbf{d}}_i(x,y)$. Before splatting, we project it onto a rigid slice pose,
yielding the endpoint estimate $\hat{\mathbf{p}}_i$ (Section~\ref{sec:splatting}).

Slice-to-volume reconstruction consists of jointly recovering the slice transformations
$\{T_i\}_{i=1}^{n}$ and volume $v$ from the observed slices
$\{\mathbf{s}_i\}_{i=1}^{n}$. CoverSVR replaces iterative pose and volume updates with
feed-forward motion estimation and splatting. It predicts a per-pixel displacement field
for every slice in a single pass, projects it onto a rigid slice pose, then splats the
motion-corrected slices into a volume.
Splatting also records which slices contribute to each voxel, providing voxel-level
coverage information.

\subsection{Slice Motion Estimation}
\label{sec:motion}

CoverSVR estimates the motion of every slice in a single feed-forward pass.
It consists of: 1) a slice encoder that embeds each slice independently;
2) a cross-slice feature aggregation module that integrates information across all slices
and stacks; and 3) a displacement head that predicts a per-pixel 3D displacement field
for each slice. We describe each in turn.

\textbf{1. Slice encoder.} Each slice $\mathbf{s}_i \in \mathbb{R}^{H \times W}$ is
independently encoded by PUMIT~\cite{pumit2024}, a Vision Transformer (ViT-Base) encoder pretrained on
medical imaging data. We replicate each slice across three channels and process it with
PUMIT's patch embedding and 12 transformer layers.
The encoder produces a $\frac{H}{16} \times \frac{W}{16}$ grid of 768-dimensional patch
tokens (the CLS token is discarded). To encode each slice's stack identity and position
within the stack, we add a learned stack-identity embedding
$\mathbf{e}_{j(i)}^{\mathrm{stack}} \in \mathbb{R}^{768}$ and slice-index embedding
$\mathbf{e}_{k(i)}^{\mathrm{slice}} \in \mathbb{R}^{768}$ to every patch token, together with a
learned input-format embedding for inputs that follow FC-SVR's cropped single-stack convention.
The embedding tables support up to 10 stacks and 512 slice positions, respectively.

\textbf{2. Cross-slice feature aggregation.} The resulting tokens are
processed by 12 attention blocks adapted from VGGT~\cite{wang2025vggt}. Each block first
applies self-attention independently within each slice, which we call frame attention.
It then applies global
self-attention to a single sequence of patch tokens from all slices and stacks.
Before each attention operation, we apply 2D Rotary Position Embeddings
(RoPE)~\cite{su2024roformer} to encode each patch's in-plane position.
This sequence-based formulation supports variable numbers of slices and stacks.

\textbf{3. Dense displacement prediction.} We concatenate the final frame and global
features to produce a 1536-dimensional token for each patch. For each slice, we arrange
these tokens into the $\frac{H}{16} \times \frac{W}{16}$ patch grid.
A lightweight per-slice CNN predicts a coarse displacement field at patch resolution.
It uses two $3{\times}3$ convolutions ($1536 \to 256 \to 3$) with ReLU.
We bilinearly upsample the field to the original slice resolution $H \times W$.
The resulting displacement field $\hat{\mathbf{d}}_i \in
\mathbb{R}^{H \times W \times 3}$ specifies the 3D offset of each slice pixel.

\subsection{Splatting-Based Reconstruction}
\label{sec:splatting}
Each slice moves rigidly (Section~\ref{sec:acquisition}), whereas the predicted
displacement field is unconstrained. As in cSVR~\cite{firenze2026}, we project
each slice's dense endpoints onto a rigid transformation before splatting. For slice $i$,
we compute the rigid transformation $\hat{T}_i$ that minimizes
$\sum_{x,y} m_i(x,y)\,\lVert \hat{T}_i\mathbf{q}_i(x,y)-\tilde{\mathbf{p}}_i(x,y)\rVert^2$,
where $m_i$ is the slice's binary foreground mask. This orthogonal Procrustes problem has a
closed-form solution. The projected endpoints
$\hat{\mathbf{p}}_i(x,y)=\hat{T}_i\mathbf{q}_i(x,y)$ are used for splatting, coverage
estimation, and evaluation. The network is trained on the dense fields; the projection
requires no iteration.

We reconstruct a 3D volume by splatting all slices into a common voxel grid.
Each pixel $(x,y)$ of slice $\mathbf{s}_i$ contributes to neighboring voxels around
its predicted endpoint $\hat{\mathbf{p}}_i(x,y)$ (Section~\ref{sec:acquisition})
through differentiable trilinear interpolation~\cite{interpol}.
As in FC-SVR~\cite{fcsvr2024}, a binary mask excludes background padding.
This ensures that partial or irregularly shaped slices contribute only their acquired anatomy.
We accumulate contributions from all $n$ slices into two volumes in
$\mathbb{R}^{X \times Y \times Z}$: the weighted intensity sum
$\mathbf{V}_{\mathrm{num}}$ and the sum of trilinear weights $\mathbf{V}_{\mathrm{den}}$.
A voxel with $\mathbf{V}_{\mathrm{den}}(\mathbf{x})>0$ includes data from at least one slice.
Dividing the intensity sum by the weighted sum yields the raw volume reconstruction:
\begin{equation}
\label{eq:splat}
\hat{\mathbf{V}}_{\mathrm{splat}}(\mathbf{x}) =
\begin{cases}
\mathbf{V}_{\mathrm{num}}(\mathbf{x}) / \mathbf{V}_{\mathrm{den}}(\mathbf{x}),
& \mathbf{V}_{\mathrm{den}}(\mathbf{x}) > 0\\
0, & \mathbf{V}_{\mathrm{den}}(\mathbf{x}) = 0
\end{cases}
\end{equation}
To fill regions without direct slice support and suppress splatting artifacts, we process
$\hat{\mathbf{V}}_{\mathrm{splat}}$ with the frozen 3D inpainting U-Net from
FC-SVR~\cite{fcsvr2024}. We use this network without modification or retraining for
coverage estimation and acquisition guidance. Its output is the final reconstruction
$\hat{\mathbf{V}}$. We separately evaluate a fine-tuned variant for the three-stack
PSNR comparison.

\subsection{Voxel-Wise Coverage Estimation}
\label{sec:coverage}

We estimate coverage as the fraction of the estimated brain extent
supported by acquired slices. We compute both predicted and ground-truth coverage on
the $128^3$ reconstruction grid with 1.6\,mm isotropic voxels.

\textbf{1. Observed region.} The observed region contains voxels with positive
accumulated splatting weight, indicating support from at least one acquired slice
(Eq.~\eqref{eq:splat}):
\begin{equation*}
    \Omega_{\mathrm{obs}} = \{\, \mathbf{x} : \mathbf{V}_{\mathrm{den}}(\mathbf{x}) > 0 \,\}.
\end{equation*}

\textbf{2. Brain extent.} We estimate the brain extent, including unsampled regions,
from the inpainted reconstruction $\hat{\mathbf{V}}$:
\begin{equation}
\label{eq:extent}
\Omega_{\mathrm{exp}} = \operatorname{fill}\bigl(\operatorname{close}(\hat{\mathbf{V}} >
\theta)\bigr).
\end{equation}
To obtain the brain mask, we threshold the inpainted reconstruction at $\theta = 0.05$ and apply morphological closing and hole filling.

\textbf{3. Coverage fraction and gap map.} The fraction is:
\begin{equation}
\label{eq:coverage}
\mathrm{cov} = \frac{\lvert \Omega_{\mathrm{obs}} \cap \Omega_{\mathrm{exp}}
\rvert}{\lvert \Omega_{\mathrm{exp}} \rvert}.
\end{equation}
The coverage-gap map $\Omega_{\mathrm{gap}} = \Omega_{\mathrm{exp}} \setminus
\Omega_{\mathrm{obs}}$ identifies estimated brain voxels without slice support.
FC-SVR~\cite{fcsvr2024} also accumulates this support; CoverSVR relates it to an
estimated brain extent and uses the resulting gap map to guide follow-up acquisition
(Section~\ref{sec:policy}).

\subsection{Coverage-Guided Acquisition}
\label{sec:policy}
CoverSVR uses the coverage-gap map to prescribe follow-up partial stacks that target the
remaining gaps. Because CoverSVR operates in a learned reconstruction space, the selected
follow-up region must be mapped back to scanner coordinates. We do this by rigidly
registering the latest stack's predicted central-slice pose to its prescribed pose and
applying the resulting transformation to the follow-up partial stack.

To select each follow-up stack, we perform an exhaustive search. A candidate is a
partial stack of $L$ contiguous slices,
defined by an orientation (axial, coronal, or sagittal) and a starting offset along that
axis. Its footprint is the set of voxels that its slices sample. We enumerate all
candidates whose footprint lies within the reconstruction grid and select the one whose
footprint contains the maximum number of gap voxels $\Omega_{\mathrm{gap}}$, independently of the
calibrated coverage percentage. Since all candidates
have the same number of slices, they have the same acquisition cost, so the search compares
placement alone. After each follow-up, we re-estimate slice motion from all acquired
slices and re-splat them using the updated poses to recompute the gap map.
All updated predictions are rigidly anchored to the initial stack's prescribed
central-slice pose so that the reconstruction frame remains aligned with the frozen
brain extent. The brain
extent $\Omega_{\mathrm{exp}}$ estimated from the initial stack remains fixed, keeping
the coverage denominator constant across iterations. Consequently, errors in the
initial extent estimate may persist across iterations.

\section{Experiments}
\label{sec:experiments}

\paragraph{\normalsize{Dataset and simulation}}
We use 80 fetal brain volumes from FeTA 2.1~\cite{feta2021,feta2021dataset}, with 68
training and 12 test subjects in disjoint splits, as in FC-SVR~\cite{fcsvr2024}.
For FC-SVR and both CoverSVR variants, we simulate eight acquisitions per test subject (96
cases) using FC-SVR's augmentation protocol~\cite{fcsvr2024}.
FeTA consists of anonymized, publicly available data acquired and released under the
ethical approval of the contributing institutions~\cite{feta2021dataset}; no additional
ethical review or informed consent was therefore required for this study.

FC-SVR, SVoRT v2, and cSVR use different motion-simulation protocols in their released
evaluations. For controlled comparisons, we standardize the motion ranges following
FC-SVR~\cite{fcsvr2024}. To represent variation in fetal orientation relative to the
prescribed acquisition planes, we sample an initial rotation uniformly over
$\pm180^{\circ}$, shared across the acquisition. Within each stack, a continuous
rigid-motion trajectory simulates movement between slices, with rotations up to
$\pm20^{\circ}$ and translations up to $\pm10\%$ of the field of view (FOV).
For multi-stack acquisitions, we also apply between-stack rotations up to
$\pm20^{\circ}$ and translations up to $\pm10\%$ of the FOV to simulate fetal movement
between stacks. For all comparisons, we simulate slices with a 3.2\,mm boxcar
through-plane PSF and 3.2\,mm center-to-center spacing. The complete and partial single-stack
comparisons use brain-cropped acquisitions following FC-SVR's released protocol~\cite{fcsvr2024}.
The three-stack comparison uses acquisitions simulated over the full FOV. We assess
reconstructions by comparison with the 0.8\,mm isotropic reference volumes.

\paragraph{\normalsize{Training and implementation}}
We train two models. \textbf{CoverSVR} is trained on partial and complete single- and
multi-stack inputs. \textbf{CoverSVR (Single)} is trained only on complete inputs in
FC-SVR's cropped single-stack convention, for ablations and paired comparison with
FC-SVR.
During unified CoverSVR fine-tuning, we sample with equal probability three input
configurations:
1) a complete single stack; 2) a complete stack plus a partial stack of at least
15 contiguous slices; and 3) three complete stacks. Half of the single-stack samples use
FC-SVR's brain-cropped input convention, and half retain the full field of view.
Multi-stack orientations
are selected from three orthogonal directions.

We train CoverSVR (Single) for 300K steps using FC-SVR's squared endpoint
loss~\cite{fcsvr2024}, AdamW, batch size 1, a learning rate of $3 \times 10^{-5}$,
and polynomial decay. We initialize the unified CoverSVR from this model and fine-tune it
for an additional 100K steps on partial and complete single- and multi-stack inputs,
using the same base learning rate and polynomial decay. We use a Huber endpoint loss
with a threshold of 1.6\,mm ($\delta=1$ in model-grid coordinates). Both losses are
computed after a single global rigid alignment to the ground truth. We jointly fine-tune the
PUMIT encoder~\cite{pumit2024} at $0.1\times$ the base learning rate. Training uses a
single NVIDIA RTX 4090 GPU; inference times are measured on a single H100 80GB.
We fine-tune the released FC-SVR inpainter for three-stack inputs, providing each stack's
splat as a separate input channel. Training uses clean-volume supervision on newly
simulated acquisitions from 60 training subjects, with checkpoint selection on the
remaining eight.

\paragraph{\normalsize{Methods comparison and evaluation configurations}}
We compare CoverSVR with FC-SVR~\cite{fcsvr2024}, SVoRT v2~\cite{svort2022}, and
cSVR~\cite{firenze2026}.

\emph{FC-SVR.}
We re-evaluate FC-SVR using the authors' released code and pretrained model. FC-SVR also
predicts dense displacement fields; we apply the same per-slice rigid projection
(Section~\ref{sec:splatting}) to them, which lowered its mean EPE.

\emph{SVoRT v2.}
We evaluate SVoRT v2 using the released weights and inference code.
This revised model was released in the SVoRT repository~\cite{svort2022} without an
accompanying publication. For complete-stack comparisons, we supply the slices from the
first to the last slice containing foreground, following SVoRT's input convention.
Volumes are reconstructed with SVoRT v2's native conjugate-gradient method. For EPE, we convert its
predicted rigid transforms into dense per-pixel displacement fields and apply the same
rigid alignment used for other methods.

\emph{cSVR.}
We evaluate cSVR on identical three-stack inputs using its released stack-ordering
network, which assigns stacks to sagittal, coronal, and axial input slots and optionally
flips them by $180^{\circ}$. For reference, we also report an oracle variant with
ordering and flips determined from ground-truth poses.
We obtain endpoints from the per-slice rigid poses given by cSVR's released projection of
its predicted displacements and apply the same rigid alignment before computing EPE. To
maintain a fully feed-forward comparison, we omit cSVR's optional iterative pose
refinement. For PSNR, we splat the slices at these rigid poses and apply the frozen FC-SVR
inpainter to the resulting volume.

\paragraph{\normalsize{Evaluation metrics}}
We follow FC-SVR's protocol for motion and reconstruction metrics~\cite{fcsvr2024}.
\emph{Motion endpoint error (EPE)} measures the mean Euclidean distance, in millimeters,
between predicted endpoints $\hat{\mathbf{p}}_i$ and ground-truth endpoints
$\mathbf{p}_i^{\mathrm{gt}}$, computed from the known simulated slice poses
(Section~\ref{sec:acquisition}). For each acquisition, we first align all predicted endpoints
to the ground truth with a single rigid transformation computed by singular value
decomposition. This removes differences in the global coordinate frame while preserving
relative slice geometry.

\emph{Slice peak signal-to-noise ratio (PSNR)} compares slices resampled from the
reconstructed and ground-truth volumes at the same globally aligned predicted endpoints.
\emph{Volume PSNR} compares the reconstruction with the clean ground-truth volume.
Both metrics use intensities clamped to $[0,1]$ and include only locations with nonzero
ground-truth intensity.

\emph{Anatomical coverage} is the \% of the brain extent supported by
acquired slices (Eq.~\eqref{eq:coverage}). For predicted coverage, we use CoverSVR's
predicted endpoints and estimate the brain extent by thresholding the inpainted
reconstruction, followed by morphological closing and hole filling
(Eq.~\eqref{eq:extent}). For ground-truth coverage, we use the ground-truth endpoints
and the brain mask obtained by applying the same thresholding, closing, and hole filling
(Eq.~\eqref{eq:extent}) to the ground-truth volume. Section~\ref{sec:results_closed_loop} reports coverage at fixed follow-up
slice budgets.

\emph{Coverage-estimation accuracy} measures agreement between predicted and ground-truth
coverage using Pearson's correlation coefficient $r$ and mean absolute error (MAE),
reported in percentage points (pp).
\emph{Inference time} is the mean wall-clock time per acquisition for the motion
network's forward pass.

\paragraph{\normalsize{Statistical evaluation}}
Each of the 12 subjects contributes eight simulated acquisitions, so we use the subject
as the unit of analysis. We compute 95\% confidence intervals (CIs) using 100,000 bootstrap
draws. Each draw samples 12 subjects with replacement, retains their eight acquisitions,
and recomputes the statistic. We apply hypothesis tests to coverage-guided follow-up,
comparisons with existing SVR methods, and ablation experiments.
We compare paired subject means, each averaged over eight acquisitions, with exact
two-sided Wilcoxon signed-rank tests with Holm correction within each test family.
For the ablations, the three EPE comparisons between each variant and the full model
form a separate test family.

\subsection{Accuracy of Coverage Estimation}
\label{sec:results_coverage}

Coverage-guided acquisition requires an estimate of how much anatomy has been observed.
In a controlled simulation benchmark, we compare CoverSVR's coverage estimate
(Eq.~\eqref{eq:coverage}) with ground-truth coverage across acquisition completeness levels.

\begin{figure}[tbp]
\centering
\includegraphics[width=0.85\linewidth,alt={Predicted versus ground-truth brain coverage, with Pearson correlation 0.967 and mean absolute error 4.0 percentage points.}]{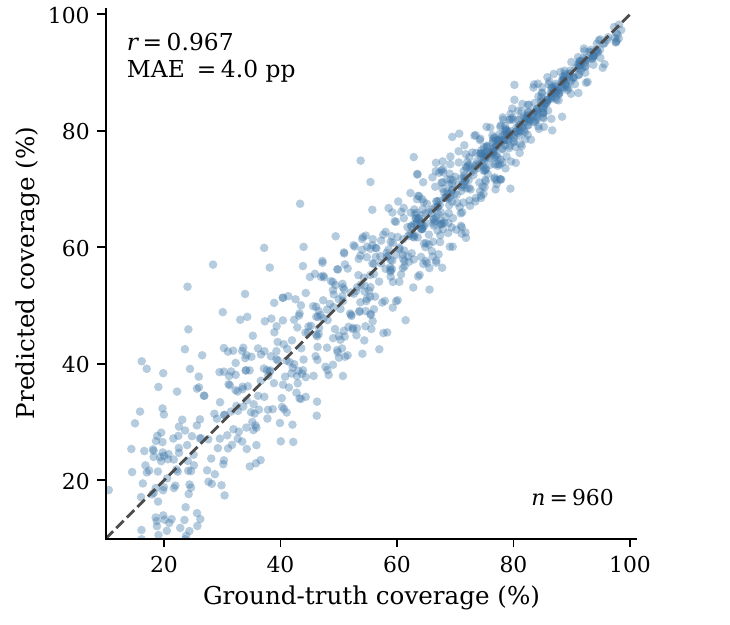}
\caption{\textbf{Coverage-estimation accuracy.} Predicted vs.\ ground-truth coverage
across 96 acquisitions at ten observation fractions (960 paired observations). Pearson's
$r$ was 0.967 (subject-clustered 95\% CI, 0.959--0.974), and MAE was 4.0\,pp (95\% CI,
3.6--4.4\,pp). The dashed line marks perfect agreement.}
\label{fig:coverage_acc}
\end{figure}

To assess coverage accuracy, we simulate partial acquisitions: for each of the 96 test
cases, we retain the central 10\% to 100\% of foreground slices at ten fractions, yielding
960 paired coverage values. Foreground slices are identified from the ground-truth masks; all predicted slices are aligned to ground truth using a single rigid transformation prior to evaluation. We compute coverage using Eq.~\eqref{eq:coverage}, with CoverSVR's
predicted endpoints and the brain mask estimated from its inpainted reconstruction.
Reference coverage uses the ground-truth endpoints and brain mask.

To correct bias from applying the full-stack-trained inpainter to partial inputs, we add
a per-fraction offset $b_f$ to the predicted coverage percentage. Each offset is estimated
as the mean difference between ground-truth and predicted coverage across the 68 training
subjects. We then assess agreement between the corrected estimates and ground-truth
coverage on the held-out acquisitions using Pearson's $r$ and MAE, with 95\% CIs
(Section~\ref{sec:experiments}, Statistical evaluation).

CoverSVR's calibrated coverage estimate tracked ground-truth coverage
with Pearson's $r{=}0.967$ (subject-clustered 95\% CI, 0.959--0.974). Overall MAE was
4.0\,pp (95\% CI, 3.6--4.4\,pp). In the high-coverage regime (${>}90\%$), MAE was
1.2\,pp (Fig.~\ref{fig:coverage_acc}). Without calibration the estimates remained correlated
($r{=}0.930$) but were more biased (MAE 8.5\,pp). We apply these offsets only in
the coverage-accuracy benchmark, while follow-up prescriptions use the
uncalibrated gap map (Section~\ref{sec:results_closed_loop}).

\begin{figure}[tbp]
\centering
\includegraphics[width=0.85\linewidth,alt={Motion endpoint error versus the observed fraction of foreground slices for CoverSVR, FC-SVR, and SVoRT v2.}]{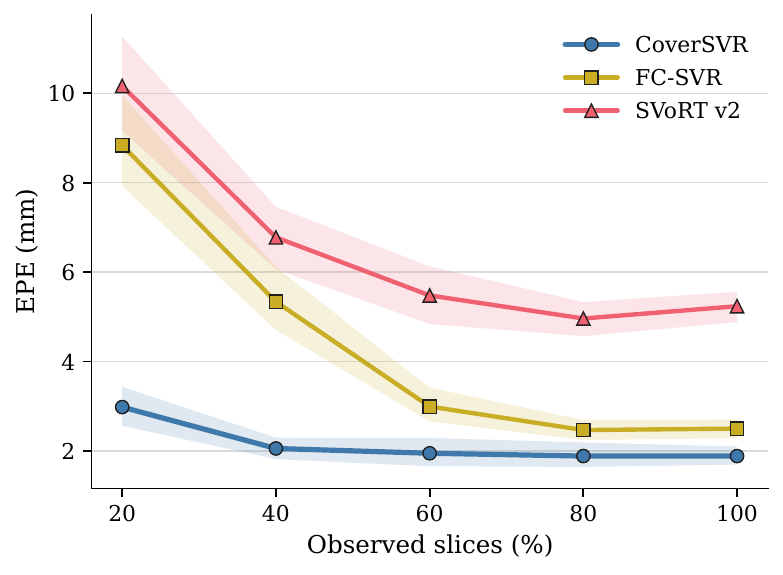}
\caption{\textbf{Robustness to partial acquisitions.} Motion EPE generally decreases
as the observed fraction increases for CoverSVR, FC-SVR~\cite{fcsvr2024}, and
SVoRT~v2~\cite{svort2022}. All methods use matched cropped inputs and the common motion
protocol.
Observed fractions refer to foreground slices only.
Markers show means across the 96 acquisitions; shaded regions are subject-clustered 95\%
confidence intervals.}
\label{fig:partial_epe}
\end{figure}

\subsection{Partial and Interrupted Acquisitions}
\label{sec:results_partial}

Incomplete stacks arise during interrupted scans and targeted partial acquisitions.
We evaluate motion estimation from partial stacks and recovery after an interruption.
Both experiments use the unified CoverSVR model and 96 held-out acquisitions from
12 subjects.

\paragraph{\normalsize{Partial stacks}}
We select centered subsets containing 20\%, 40\%, 60\%, 80\%, or 100\%
of each complete stack's foreground slices. All fractions come from the same underlying
acquisition, keeping motion and acquisition settings fixed across fractions.
Each method uses one partial stack as input. All methods use matched cropped inputs
and the common motion protocol.
We report mean EPE with subject-clustered 95\% confidence intervals.

We trained CoverSVR on partial acquisitions. The baseline models were used as provided
and had not been trained on partial stacks. At 20\% observed slices, CoverSVR achieved
an EPE of 2.98\,mm, compared with 8.84\,mm for FC-SVR and 10.16\,mm for SVoRT v2
(Fig.~\ref{fig:partial_epe}). As more slices became available, CoverSVR's EPE decreased
to 1.88\,mm when all foreground slices were included, and the differences among methods
decreased.

\begin{figure}[tbp]
\centering
\includegraphics[width=\linewidth,alt={Initial and continuation slices reconstructed using ground-truth motion on the left and predicted motion on the right. Blue denotes initial slices, red continuation, and purple overlap.}]{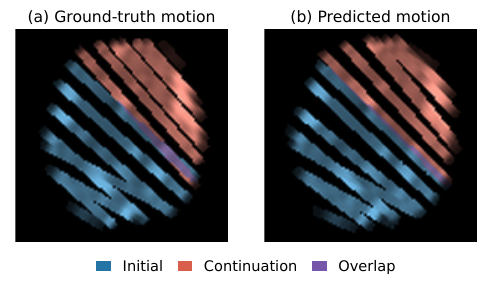}
\caption{\textbf{Resuming an interrupted acquisition.}
Initial and continuation slices are splatted jointly using ground-truth poses
(left) or predicted rigid poses (right). Blue: initial; red: continuation;
purple: overlap. Predicted poses closely follow ground truth.}
\label{fig:continuation}
\end{figure}

\paragraph{\normalsize{Interrupted acquisitions}}
\label{sec:results_stitch}
Each acquisition starts with a randomly oriented stack, interrupted after a random
25--75\% of its brain slices. We resume two slice positions before CoverSVR's rounded
estimate of the last acquired slice, then continue in the original direction to the
prescribed end of the stack. Motion within and between the two parts follows the common
simulation protocol (rotations up to $\pm20^{\circ}$ and translations up to $\pm10\%$
of the FOV).

The continuation retains the original stack identity, with slice indices assigned
according to the prescribed positions, to match the training input format.
CoverSVR reconstructs both parts jointly, without separate registration
(Fig.~\ref{fig:continuation}).

We compare motion EPE over all acquired slices and ground-truth coverage with the same
stack acquired without interruption. For acquisition cost, we compare the additional
slice positions acquired with the total of 64 slices required for a full repeat stack.

The interrupted part initially covered 40.4\% of the brain. After continuation,
coverage reached 87.3\%, compared with 87.6\% for the uninterrupted stack
(paired difference $-0.30$\,pp; 95\% CI $-2.40$ to 1.81).
Motion EPE was 2.27\,mm versus 1.89\,mm
(paired difference 0.38\,mm; 95\% CI 0.16 to 0.61).
The continuation required 37.0 additional slices on average, 42\% fewer than a full
repeat stack (95\% CI 40--44\%; Table~\ref{tab:interrupted}).

\begin{table}[tbp]
\centering
\caption{\textbf{Recovery from interrupted acquisitions.}
  Mean$\pm$SD over 96 acquisitions (12 subjects $\times$ 8 motion realizations).
  Slices acquired include slices that do not intersect the brain.}
\label{tab:interrupted}
\small
\setlength{\tabcolsep}{2.6pt}
\newcommand{\stk}[2]{\begin{tabular}[c]{@{}c@{}}#1\\\relax #2\end{tabular}}
\begin{tabular}{@{}lccc@{}}
\toprule
Input & \stk{Slices}{acquired} & \stk{EPE}{(mm) $\downarrow$} & \stk{GT coverage}{(\%) $\uparrow$} \\
\midrule
Uninterrupted stack & 64 & 1.89$\pm$0.60 & 87.6$\pm$8.3 \\
Interrupted part only & 30.6 & 2.39$\pm$1.72 & 40.4$\pm$20.4 \\
\textbf{Interrupted + continuation} & \textbf{67.7} & \textbf{2.27$\pm$1.18} & \textbf{87.3$\pm$11.1} \\
\bottomrule
\end{tabular}
\end{table}

\subsection{Coverage-Guided Follow-Up Efficiency}
\label{sec:results_closed_loop}

We test whether targeting predicted coverage gaps improves anatomical coverage at the
same follow-up slice budget. We compare adaptive acquisition with sequential acquisition
along a fixed orthogonal stack. We also compare 32 and 48 adaptive follow-up slices
with a complete 64-slice follow-up stack.

Follow-up begins after an initial complete 64-slice axial stack. The gap-based search
in Section~\ref{sec:policy} chooses the orientation and starting position of each
follow-up partial stack using CoverSVR's current predicted coverage-gap map.
We compare it with a non-adaptive baseline that acquires the same
number of follow-up slices sequentially from a prescribed 64-slice coronal stack.
The complete 64-slice coronal acquisition serves as the full-stack reference.
For CoverSVR, the follow-up partial stack length is fixed to $L=16$ slices and the policy is run for
four iterations. After each partial stack is acquired, CoverSVR updates the reconstruction and
coverage-gap map using all slices acquired up to that point before proposing the next
partial stack. This produces cumulative follow-up budgets of 16, 32, 48, and 64 slices.
The
non-adaptive baseline is evaluated at the same budgets using the corresponding prefixes
of the coronal stack.

\begin{figure}[tbp]
\centering
\includegraphics[width=\linewidth,alt={Ground-truth brain coverage after 16, 32, 48, and 64 adaptive or sequential follow-up slices.}]{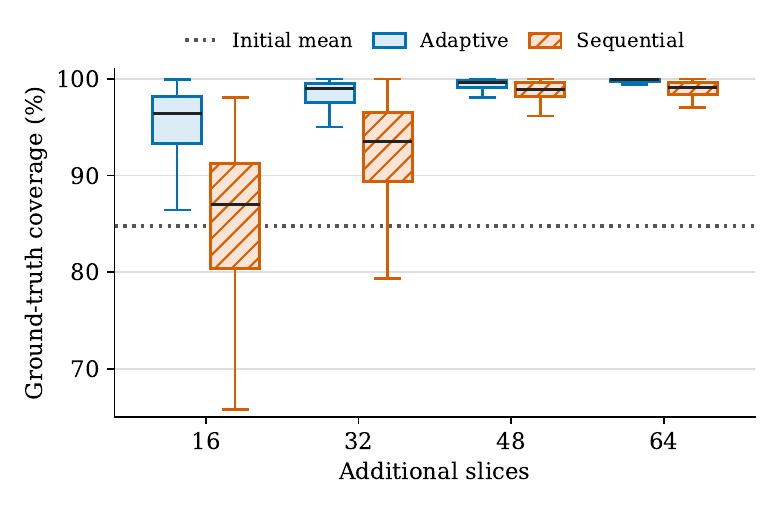}
\caption{\textbf{Coverage-guided follow-up acquisition.}
Ground-truth anatomical coverage across 96 acquisitions after 16, 32, 48,
and 64 follow-up slices. CoverSVR adaptively selects 16-slice partial stacks, while the
sequential baseline acquires the corresponding number of slices from a fixed coronal
stack, with 64 slices constituting the complete stack. Boxes show the median and
interquartile range, whiskers extend to $1.5\times$ the interquartile range, and
outliers are omitted for clarity. The dotted line marks the initial mean coverage.}
\label{fig:pareto_coverage}
\end{figure}

\begin{figure*}[tbp]
\centering
\setlength{\tabcolsep}{0pt}
\setlength{\fboxsep}{0pt}
\includegraphics[width=\linewidth,alt={Axial images comparing the motion-corrupted input, ground truth, and FC-SVR and CoverSVR reconstructions before and after inpainting.}]{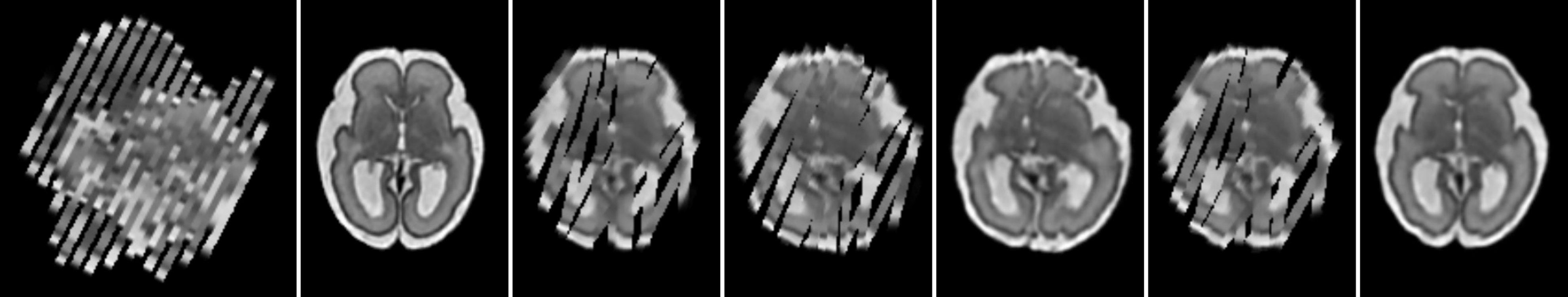}\\[2pt]
\begin{tabular}{@{}>{\centering\arraybackslash}p{0.1906\linewidth}
  *{5}{>{\centering\arraybackslash}p{0.1351\linewidth}}
  >{\centering\arraybackslash}p{0.1338\linewidth}@{}}
 {\footnotesize (a) Slice Stack} &
 {\footnotesize (b) GT} &
 {\footnotesize\shortstack{(c) GT Motion\\(Splatted)}} &
 {\footnotesize\shortstack{(d) FC-SVR\\(Splatted)}} &
 {\footnotesize\shortstack{(e) FC-SVR\\(Inpainted)}} &
 {\footnotesize\shortstack{(f) CoverSVR\\(Splatted)}} &
 {\footnotesize\shortstack{(g) CoverSVR\\(Inpainted)}} \\
\end{tabular}
\caption{\textbf{Axial views of single-stack reconstructions on a representative FeTA 2.1 case.}
Axial views comparing FC-SVR~\cite{fcsvr2024} and CoverSVR under
identical motion-corrupted inputs. (a)~The motion-corrupted slice
stack at its prescribed slice positions, globally aligned to the ground truth.
(b)~Ground-truth volume. (c)~Slices splatted with the ground-truth motion.
(d,f)~Splatted volumes from each method's predicted motion, before inpainting.
(e,g)~Final reconstruction after the shared frozen FC-SVR inpainter~\cite{fcsvr2024}.
(b)--(g) are cropped to the same field of view around the brain.
CoverSVR's splatted slices (f) more closely resemble the ground-truth-motion splat (c)
than FC-SVR's (d), and after inpainting, CoverSVR's reconstruction (g) more closely
resembles the ground-truth anatomy (b) than FC-SVR's reconstruction (e).}
\label{fig:h2h_qualitative}
\end{figure*}

Adaptive and sequential follow-up use the same simulator, with matched random seeds.
Follow-up retains the initial fetal pose and adds between-stack motion using the ranges
defined in Section~\ref{sec:experiments}. We evaluate the same 96 acquisitions.
We test four
contrasts with Holm correction (Section~\ref{sec:experiments}, Statistical evaluation):
adaptive acquisition with 32 and 48 slices versus the complete 64-slice stack, and
adaptive versus sequential acquisition at 48 and 64 slices.

The initial axial stack yielded a mean ground-truth coverage of $84.77\%$.
Adaptive acquisition achieved higher mean coverage than sequential acquisition at every
evaluated follow-up budget (Fig.~\ref{fig:pareto_coverage}). With 48 follow-up slices,
it exceeded the coverage of the complete 64-slice coronal stack by 0.63\,pp
(subject-clustered 95\% CI, 0.29--0.95; Holm-adjusted $p=0.0137$), using 25\% fewer
prescribed slices. At the same 48-slice budget, the gain over sequential acquisition
was 0.80\,pp (95\% CI, 0.43--1.15; Holm-adjusted $p=0.0103$). With 32 adaptive slices,
coverage remained slightly below the complete-stack reference, although the difference
was not significant (Holm-adjusted $p=0.129$).

We also test whether the predicted gap map identifies the right region for follow-up,
without simulating the subsequent acquisition or reconstruction. In this separate
localization analysis, we use centered contiguous partial inputs containing 10\% to
100\% of the stack's foreground slices. For each partial input, we use the ground-truth
gap map to find the 16-slice partial
stack containing the most missing anatomy. We then select a partial stack using
CoverSVR's predicted gap map and report the missing anatomy it captures as a percentage
of that maximum, measured using the ground-truth gap map.

The predicted gap map selected effective follow-up partial stacks. Across all observed
fractions, CoverSVR's selected partial stack captured 94.9\% of the
maximum gap coverage available to a 16-slice partial stack. Even with only 10--30\% of the slices
observed, it captured 88.4\% of the corresponding maximum. This indicates that the
predicted coverage-gap map was sufficiently accurate to guide follow-up acquisition toward
the remaining gaps.

\subsection{Comparison with Existing SVR Methods}
\label{sec:results_benchmark}

CoverSVR is designed for partial acquisitions and acquisition guidance. We also compare
it with existing SVR methods on matched complete-stack acquisitions in terms of
motion-estimation accuracy, reconstruction quality, and inference time
(Table~\ref{tab:svr_comparison}). The single-stack comparison uses brain-cropped inputs,
with representative reconstructions shown in Fig.~\ref{fig:h2h_qualitative}.

\begin{table}[tbp]
\centering
\caption{\textbf{Comparison with existing SVR methods.}
EPE and PSNR are mean$\pm$SD across 96 acquisitions; times are mean eager-mode
network-forward times.
$^{\dagger}$Oracle stack ordering from ground-truth poses.
$^{\ddagger}$Fine-tuned inpainter; other CoverSVR rows use the original frozen FC-SVR
inpainter.
}
\label{tab:svr_comparison}
\small
\setlength{\tabcolsep}{1.1pt}
\begin{tabular}{@{}cl cccc@{}}
\toprule
& & \textbf{EPE} & \textbf{Slice PSNR} & \textbf{Vol.\ PSNR} & \textbf{Time} \\
& \textbf{Method} & \textbf{(mm)}\,$\downarrow$ & \textbf{(dB)}\,$\uparrow$ &
\textbf{(dB)}\,$\uparrow$ & \textbf{(s)}\,$\downarrow$ \\
\midrule
\multirow{4}{*}{\rotatebox[origin=c]{90}{\textbf{1 Stack}}}
& SVoRT v2~\cite{svort2022} &
  5.60$\pm$2.52 &
  14.64$\pm$1.83 &
  14.08$\pm$1.86 &
  0.076 \\
& FC-SVR~\cite{fcsvr2024} & 2.50$\pm$0.99 & 16.25$\pm$2.08 & 15.98$\pm$1.97 & 0.067 \\
& CoverSVR & 1.85$\pm$0.53 & 16.79$\pm$2.37 & 16.57$\pm$2.23 & 0.111 \\
& \textbf{CoverSVR (Single)} &
  \textbf{1.15$\pm$0.36} &
  \textbf{18.31$\pm$3.49} &
  \textbf{17.71$\pm$3.08} &
  0.111 \\
\midrule
\multirow{4}{*}{\rotatebox[origin=c]{90}{\textbf{3 Stacks}}}
& cSVR~\cite{firenze2026} &
  7.69$\pm$5.88 &
  17.28$\pm$2.27 &
  15.96$\pm$2.28 &
  0.674 \\
& \textcolor{gray}{cSVR$^{\dagger}$} &
  \textcolor{gray}{3.30$\pm$1.23} &
  \textcolor{gray}{18.64$\pm$1.66} &
  \textcolor{gray}{17.28$\pm$1.66} &
  \textcolor{gray}{0.674} \\
& SVoRT v2~\cite{svort2022} &
  3.66$\pm$1.30 &
  19.84$\pm$1.84 &
  17.95$\pm$1.74 &
  0.183 \\
& CoverSVR$^{\ddagger}$ & \textbf{2.77$\pm$0.64} & \textbf{20.31$\pm$1.14} & \textbf{18.98$\pm$1.05} & 0.410 \\
\bottomrule
\end{tabular}
\end{table}

In the three-stack comparison, all methods use the same simulated acquisitions
before method-specific preprocessing.
CoverSVR$^{\ddagger}$ uses the fine-tuned inpainter for PSNR and shares CoverSVR's motion
predictions and EPE. Coverage estimation and acquisition guidance use the original frozen
FC-SVR inpainter.

We apply Holm correction separately to the single- and three-stack comparisons.
In the single-stack setting, we compare CoverSVR and CoverSVR (Single) with FC-SVR on
EPE, slice PSNR, and volume PSNR (six tests). In the three-stack setting, we compare
CoverSVR$^{\ddagger}$ with SVoRT v2 on the same three metrics (three tests).

Both CoverSVR variants achieved lower mean EPE and higher mean slice and volume PSNR
than FC-SVR on complete single-stack inputs (Table~\ref{tab:svr_comparison}).
Relative to FC-SVR, mean EPE decreased by 0.65\,mm for CoverSVR (subject-clustered
95\% CI, 0.40--0.91) and by 1.34\,mm for CoverSVR (Single) (95\% CI, 1.13--1.56),
improving EPE in 11 and 12 of the 12 subjects, respectively. All six improvements were
statistically significant (Holm-adjusted $p\le0.0098$).

In the three-stack comparison, CoverSVR achieved a mean motion EPE of $2.77$\,mm,
compared with $3.66$\,mm for SVoRT v2. The mean reduction was $0.89$\,mm
(subject-clustered 95\% CI, 0.54--1.25; Holm-adjusted $p=0.0049$).
cSVR achieved a mean EPE of $7.69$\,mm with its ordering network and $3.30$\,mm when
stack order and flips were determined from ground-truth poses. cSVR's stack-ordering network
selected the ground-truth-optimal order and flips in 41 of 96 acquisitions.

For online guidance, EPE is the primary metric because the coverage estimate depends on how
accurately the predicted endpoints place the acquired slices.
We also report PSNR for completeness; final image quality can be further improved
offline~\cite{kuklisova2012reconstruction,ebner2020automated,nesvor2023}.
In the three-stack comparison, CoverSVR with the fine-tuned inpainter achieved slice
and volume PSNR of $20.31$ and $18.98$\,dB, compared with $19.84$ and $17.95$\,dB
for SVoRT v2. Mean volume PSNR was $1.03$\,dB higher (subject-clustered 95\% CI,
0.60--1.47; Holm-adjusted $p=0.0044$), and mean slice PSNR was $0.47$\,dB higher
(95\% CI, $-0.11$ to 1.04; Holm-adjusted $p=0.204$).

\paragraph{\normalsize{Inference time}}
We measured network-forward times over 96 cases on a single H100 80GB GPU after
a five-case warmup. In eager mode, CoverSVR took $0.11$\,s for one stack and
$0.41$\,s for three stacks. For three stacks, SVoRT v2 took $0.18$\,s and cSVR took
$0.67$\,s (Table~\ref{tab:svr_comparison}). With \texttt{torch.compile}~\cite{ansel2024pytorch2},
bfloat16 inference, and FlashAttention~\cite{dao2022flashattention},
three-stack CoverSVR motion inference took $48$\,ms, excluding
one-time compilation.

\subsection{Ablations}
\label{sec:results_ablations}

We evaluate how alternating frame/global attention and medical imaging pretraining
contribute to motion-estimation accuracy.
All ablations use CoverSVR (Single) on the full-stack FeTA 2.1 benchmark, with
the same cohort and evaluation protocol as Table~\ref{tab:svr_comparison}. We ablate the
single-stack model because its training is substantially cheaper, making it feasible to
retrain each variant for 300K steps. In the
\emph{all-global attention} variant, every frame-attention layer is replaced with global
attention. Conversely, in the \emph{all-frame attention} variant, every global-attention
layer is replaced with frame attention. These replacements preserve the model depth and
parameter count. To
evaluate medical imaging pretraining, we replace the PUMIT-pretrained encoder with an
identically structured, randomly initialized ViT-Base trained using the same schedule.
All other architecture and training settings are unchanged. We report mean$\pm$SD EPE.

The full CoverSVR (Single) model achieved a motion EPE of $1.15\pm0.36$\,mm. Removing global
attention and using frame attention throughout produced the largest degradation,
increasing EPE to $8.16\pm1.58$\,mm. In contrast, removing frame attention and using global
attention throughout produced a smaller increase to $1.37\pm0.37$\,mm. Replacing the
PUMIT-pretrained encoder with a randomly initialized encoder increased EPE to $4.48\pm1.09$\,mm.
All three ablations had higher mean EPE than the full model for all 12 subjects
(Holm-adjusted $p=1.5\times10^{-3}$ for each comparison).
The all-frame model's large error shows the importance of cross-slice information.
Global-only attention performed much better, but alternating frame/global attention
achieved the lowest EPE, consistent with VGGT~\cite{wang2025vggt}. Frame attention
may help refine within-slice spatial relationships before global attention combines
information across slices. Medical imaging pretraining also improved accuracy under
the same encoder architecture and training schedule.

\section{Discussion}
\label{sec:discussion}

CoverSVR integrates motion estimation, reconstruction, and coverage estimation into a
feed-forward framework that supports complete and partial multi-stack acquisitions.
Its coverage estimate links reconstruction to acquisition: it identifies brain
regions without direct slice support and guides the placement of follow-up slices.
In simulation, 48 targeted follow-up slices achieved greater brain coverage than a
complete 64-slice orthogonal follow-up stack.
Since coverage gaps are unevenly distributed, the placement of follow-up slices matters.
A complete follow-up stack samples both the gaps and regions that were already observed.
Targeted partial stacks concentrate the acquisition on missing anatomy, reducing
redundant sampling. The coverage map indicates where additional data are
needed.

The calibrated coverage estimate was most accurate near completion, with an MAE of
1.2\,pp when ground-truth coverage exceeded 90\%.
Two factors may contribute to this. First, more acquired slices provide more context for estimating each
slice's position (Section~\ref{sec:results_partial}). Second, the inpainter that estimates the brain extent, trained on
complete stacks, may be less biased when more of the brain is observed.

Robustness to partial inputs is what makes follow-up and continuation possible. FC-SVR and SVoRT~v2
degraded sharply as fewer slices were observed, whereas CoverSVR remained accurate.
This enables continuation of an interrupted scan: continuation achieved similar mean coverage
to an uninterrupted stack, although EPE was higher, while requiring 42\% fewer
additional slices than a full repeat.

CoverSVR (Single) achieved the lowest motion error in the complete single-stack benchmark.
Acquisition guidance requires integrating information across successive stacks. 
In addition to jointly processing the initial and follow-up stacks, Unified CoverSVR
achieved lower single-stack motion error than FC-SVR and SVoRT v2.

Current protocols acquire several redundant stacks so that enough of the brain is covered
despite motion. A coverage estimate available during the scan could reduce this
redundancy: additional slices are concentrated on regions where the brain has not yet
been covered.
Motion inference takes 48\,ms for three stacks, which opens the door to real-time use;
compared with the roughly 30\,s needed to acquire a single-shot fast spin echo
stack~\cite{malamateniou2013motion}, this cost is minor.

\subsection*{Limitations}
\label{sec:limitations}

\paragraph{\normalsize{Simulation-based evaluation and scanner integration}}
Our evaluation is entirely simulation-based. This is necessary for the research questions studied
here, which require exact slice poses, voxel-wise ground-truth coverage, and matched
motion across alternative acquisition policies. These values cannot be obtained for
prospective fetal MRI. In particular, the anatomy that would have been captured by an
unacquired partial stack is unobservable, and different acquisition policies cannot be compared
under identical fetal motion in vivo. 

We therefore follow prior simulation-based fetal
MRI studies~\cite{svort2022,fcsvr2024,hoffmann2021headpose,mut2025e3pose}. This enables
controlled evaluation with known poses, complete coverage ground truth, and paired
acquisitions. The simulation does not model non-rigid deformation, spin-history effects,
or signal dropout. It also does not test scanner-side requirements such as prospective
slice prescription, sequence timing, and communication with the reconstruction pipeline.
The reported 48\,ms runtime covers motion inference only; prospective deployment would
also require splatting, reconstruction, prescription generation, and scanner
communication. The follow-up experiment allocates fixed slice budgets; operator interaction, clinical
stopping criteria, and autonomous scan termination were not evaluated and remain outside
the scope of this simulation study.

\paragraph{\normalsize{Dataset and anatomical scope}}
Our experiments use held-out subjects from the FeTA dataset and a frozen FC-SVR
inpainter~\cite{fcsvr2024} to estimate the brain extent used for coverage computation.
Coverage accuracy therefore depends in part on the generalization of this component.
The accuracy of the estimated brain extent may also depend on acquisition completeness,
particularly for sparse inputs.
Performance across scanners, field strengths, gestational ages, and anatomical
abnormalities outside the training distribution remains to be characterized.
Ablations were performed on CoverSVR (Single) only, because retraining the unified model
for each variant would have required substantially longer training.

The most important next steps are validation on prospectively acquired fetal MRI and
integration with an MRI pulse sequence to realize the closed loop on a scanner.

\section{Conclusion}
\label{sec:conclusion}

CoverSVR estimates, in simulated acquisitions, which parts of the fetal brain have been covered
by the acquired slices. It does so in a single feed-forward pass that also estimates slice
motion and reconstructs the volume. In simulation, coverage-guided follow-up reached higher
brain coverage than a complete stack with fewer slices. After an interruption, a short
continuation achieved coverage similar to that of an uninterrupted stack.

{\small
\bibliographystyle{IEEEtran}
\bibliography{references}
}

\end{document}